\documentclass[11pt]{amsart}

\usepackage{amsmath,amssymb,amsfonts,amsthm,graphicx}
\usepackage[usenames,dvipsnames]{color}

\newtheorem{dummy}{dummy}[section]
\newtheorem{lemma}[dummy]{Lemma}
\newtheorem{theorem}[dummy]{Theorem}

\newtheorem{proposition}[dummy]{Proposition}

\newtheorem{external}[dummy]{External result}
\theoremstyle{definition}
\newtheorem{definition}[dummy]{Definition}

\newtheorem{notation}[dummy]{Notation}

\numberwithin{equation}{section}

\newcommand{\R}{\mathbb {R}}
\newcommand{\N}{\mathbb {N}}

\usepackage{lmodern,fancyvrb}
\DeclareUnicodeCharacter{00B7}{\ensuremath{\cdot}}
\DeclareUnicodeCharacter{03B5}{\ensuremath{\varepsilon}}
\DeclareUnicodeCharacter{03B8}{\ensuremath{\theta}}
\DeclareUnicodeCharacter{03C3}{\ensuremath{\sigma}}
\DeclareUnicodeCharacter{2080}{\ensuremath{{}_0}}
\DeclareUnicodeCharacter{2115}{\ensuremath{\mathbb N}}
\DeclareUnicodeCharacter{211D}{\ensuremath{\mathbb R}}
\DeclareUnicodeCharacter{2192}{\ensuremath{\to}}
\DeclareUnicodeCharacter{2194}{\ensuremath{\leftrightarrow}}
\DeclareUnicodeCharacter{2200}{\ensuremath{\forall}}
\DeclareUnicodeCharacter{2203}{\ensuremath{\exists}}
\DeclareUnicodeCharacter{2208}{\ensuremath{\in}}
\DeclareUnicodeCharacter{2211}{\ensuremath{\sum}}
\DeclareUnicodeCharacter{221E}{\ensuremath{\infty}}
\DeclareUnicodeCharacter{2227}{\ensuremath{\land}}
\DeclareUnicodeCharacter{2264}{\ensuremath{\le}}
\DeclareUnicodeCharacter{2295}{\ensuremath{\oplus}}
\DeclareUnicodeCharacter{27E8}{\ensuremath{\langle}}
\DeclareUnicodeCharacter{27E9}{\ensuremath{\rangle}}
\usepackage[colorlinks,urlcolor=blue,linkcolor=black,citecolor=black]{hyperref}
\newcommand{\leanid}[1]{\texttt{\detokenize{#1}}}
\DefineVerbatimEnvironment{LeanCode}{Verbatim}{fontsize=\small,baselinestretch=0.94}

\begin{document}

\title[ContNN]{Neural networks in contact geometry}

\author{Mark Lowell}
\address{Pacific Northwest National Laboratory, https://www.pnnl.gov}

\author{Kevin Sackel}
\address{Susquehanna, https://sig.com}

\author{Michael Sullivan}
\address{Department and Mathematics and Statistics, University of Massachusetts Amherst}
\email{mikesullivan@umass.edu}
\thanks{MS is supported by the Simons Foundation SFI-MPS-TSM-00013380}
\thanks{We have been working on neural nets applied to symplectic and contact geometry for a couple of years.
But on the advice of colleagues, we are posting our universal approximation theorem right now without the completion of the applications, due to the rapidly developing competition from AI}

\begin{abstract}
This article introduces contact neural nets (ContNN) and proves they satisfy the universal approximation theorem in the space of (co-orientation preserving) contactomorphisms of $\R^{2n+1}.$
It suffices to use two types of contact layers, each with a single hidden neuron (a fixed nonaffine single-variable function between two trainable affine maps).
A forthcoming version of this article includes some applications.
The article contains both a conventional proof and a Lean proof.
\end{abstract}

\maketitle

\section{Introduction}

Contact geometry and its cousin symplectic geometry underlie the dynamics seen in many other sciences.
The contact structure naturally appears in thermodynamics, optics and Hamilton-Jacobi equations, for example.
Unlike symplectic dynamics which must conserve a system's phase-space volume, contact geometry also accommodates dissipative mechanics, such as damping, which changes the phase-space volume.

Our program was inspired by symplectic neural nets (SympNN)\cite{JZZTK}.
We generalize the gradient shears of SympNN to contact neural nets (ContNN).
This is analogous to contactomorphisms generalizing strict contactomorphisms, the latter of which correspond to symplectomorphisms up to constant translation in the non-symplectic coordinate.
Our ContNN can change the contact analogue of phase-space volume, whereas SympNN preserves symplectic volume.
We prove a universal approximation theorem in this setting.

\begin{theorem}
\label{thm:main}
Fix positive integers $n,r.$
Fix a nonaffine activation function $\sigma: \R \rightarrow \R$ in $C^{r+1}.$
Every ContNN is a coorientation-preserving contactomorphism in $C^r.$
A smooth diffeomorphism of $\R^{2n+1}$ is a coorientation-preserving contactomorphism if and only if it can be $C^r$-approximated by a ContNN to arbitrary accuracy on every compact set in $\R^{2n+1}.$
This remains true even if we restrict ContNN to two types of layers in equation (\ref{eq:layers}), with just one hidden unit per layer.
\end{theorem}

Preliminary numerical analysis suggests examples in which our ContNN outperforms the existing methods.
We plan to make this more comprehensive in an upcoming version of this article.
We also plan (eventually!) to show how ContNN provides new theoretical results in quantitative contact and Legendrian geometry.
The third author and Dimitroglou Rizell have proved a number of quantitative lower bounds using holomorphic curves \cite{DRS}.
No existing constructions in the literature provide contact upper bounds, aside from some simple ones, such as in \cite{DRS}, as well as the abstract existence of ones for loose Legendrians in \cite{Nakamura}.
Constructing the interesting contact maps by hand has proven to be difficult.
Since a ContNN preserves the contact structure, we can naturally optimize its quantitative cost/loss over the space of such neural nets to seek examples which improve known upper bounds.

Section \ref{sec:background} reviews some contact geometry for machine learners, with thermodynamics as a running example.
Section \ref{sec:ContNN}, which introduces a ContNN while reviewing neural nets for contact geometers, also briefly reviews existing literature.
A forthcoming Section \ref{sec:applications} will provide the numerical applications of ContNN and compare them to the existing models.
Section \ref{sec:details} gives a conventional proof of Theorem \ref{thm:main} intended for humans.
Section \ref{sec:lean} provides a computer-verified proof using Lean, a proof assistant that checks the logical validity of mathematical proofs expressed in a formal language.
The Lean proof together with instructions for independently reproducing its verification, is available at \url{https://github.com/sullivan228/ContNN-Lean}.
It does not assume on the conventional proof.
The authors completed this verification both through an AI agent and on Lean downloaded to their laptop version of Visual Studio Code.

\section{Background contact geometry}
\label{sec:background}
A typical model is where some quantity $z = z(x_1, \ldots, x_n)$ satisfies a constraint between $z,$ $x:= (x_1, \ldots, x_n),$ and $y:= (y_1, \ldots, y_n)$ given on a graph $y = \nabla z(x)$ by
$$
  \alpha:= dz - ydx := dz - \sum_i y_i dx_i =0.
$$

For example, the Gibbs relation of a simple gas states that $dU - T dS +pdV = 0$ where the internal energy $U = U(S,V) = z(x_1,x_2)$ depends on the entropy $S =x_1$ and volume $V = x_2.$
The absolute temperature is $T = y_1$ and the pressure is $p = -y_2.$
The change in internal energy $dz$ in a reversible expansion results from added heat $y_1 dx_1$ minus the work done by the expanding gas $pdV = -y_2 dx_2.$

The natural way to express this constraint is not via the specific one-form $\alpha$ but rather by all the tangent vectors at each point $m = (x,y,z)$ which are killed by (lie in the kernel of) this form $\alpha,$ namely
$$
  \xi_m = \{ v := (v_1, \ldots, v_{2n+1}) \,\,| \,\, v \in T_m\R^{2n+1}, \, \alpha(v) = 0\}.
$$
This hyperplane distribution $\xi$ is called the \emph{contact structure}.
Note that for any non-vanishing scaling function $\lambda: \R^{2n+1} \rightarrow \R$ the kernel $\xi$ of $\lambda (x,y,z) \alpha$ is independent of $\lambda.$
This distribution $\xi$ is called \emph{maximally-non-integrable}, which means the top-dimensional form $\alpha \wedge (d \alpha)^n$ never vanishes.
This condition implies that any submanifold $\Lambda \subset \R^{2n+1}$ that is tangent to $\xi$ has dimension less than or equal to $n.$
When the dimension of such $\Lambda$ equals $n,$ $\Lambda$ is called a \emph{Legendrian submanifold} (which all three authors have studied).
A \emph{contactomorphism} $\phi: \R^{2n+1} \rightarrow \R^{2n+1}$ is a diffeomorphism ($C^r$ map with $C^r$ inverse) which preserves the contact structure $\xi,$ but not necessarily the contact form.
Thus $\phi^*\alpha = \lambda \alpha$ for some non-vanishing \emph{conformal factor} $\lambda = \lambda(x,y,z).$
If $\lambda >0$ everywhere we say $\phi$ is co-orientation preserving, if $\lambda <0$ $\phi$ is co-orientation reversing, and if $\lambda \equiv 1$ $\phi$ is strict.
A \emph{strict} contactomorphism preserves contact volume $\alpha \wedge (d\alpha)^n.$

Returning to the thermodynamics example, $\xi$ contains all the different (infinitesimal) changes in equilibrium state that are allowed.
For $T >0,$ one might consider how the change in entropy is due to the change in energy and the change in volume $dS = \frac{1}{T} dU + \frac{p}{T} dV.$
Then the kernel of this relation is exactly the same $\xi.$
The thermodynamic translation of the above maximally non-integrability conditions imply: (1) for a reversible process, the heat $TdS$ and work $pdV,$ integrated over some path, may depend on the path taken and not just the path's endpoints; (2) equality of mixed partials of $U$ gives the Maxwell relation $\left( \frac{\partial T}{\partial V} \right)_S = -\left( \frac{\partial p}{\partial S} \right)_V.$
A particular Legendrian surface (since $n = 2$ in this case) represents the equilibrium states of a particular gas.
The above coordinate change $(S,V,T, -p, U) \mapsto (U,V, 1/T, p/T, S)$ is a contactomorphism with conformal factor $\lambda = -\frac{1}{T}.$

\section{ContNN}
\label{sec:ContNN}

Machine learning is about searching for a function which optimizes some objective. 
The space of neural networks has, in many cases, been an effective space in which to search.

\subsection{Definition of ContNN}

Fix the dimension $2n+1$ and the degree of smoothness $r$ from Theorem \ref{thm:main}.
Denote $c \in C^{r+1}(\R^n)$ as a trainable, or \emph{learned} potential function and $\lambda = e^\rho \in C^{r+1}(\R^n)$ as a learned conformal factor.

We first review SympNN \cite{JZZTK} in our notation.
Let $L^{\tiny{\mbox{symp}}}(x,y) = (y,-x)$ denote the clockwise rotation by $\frac{\pi}{2}$ of each symplectically paired set of coordinates $(x_i, y_i),$ which preserves the symplectic volume.
Define the \emph{shears}
$$
  A^{\tiny{\mbox{symp}}}_c(x,y)  := (x,y+ \nabla c(x)), \quad
  B^{\tiny{\mbox{symp}}}_c(x,y)  := (x - \nabla c(y),y) = (L^{\tiny{\mbox{symp}}})^{-1} A^{\tiny{\mbox{symp}}}_c L^{\tiny{\mbox{symp}}} (x,y).
$$
These are also symplectomorphisms.
Compositions of such form a SympNN, and are its individual \emph{layers}.
An \emph{activation} function in a neural net is part of the NN's \emph{architecture}, meaning it is fixed beforehand and not trained.
In the case of a SympNN, its activation is $\sigma'$ where $\sigma(u), u \in \R^n$ appears in the trained \emph{potential} function $c.$

Jin et al consider special cases of these layers, and label them as follows \cite{JZZTK}.
\begin{itemize}
\item Linear shear: Set $c(u) = \frac{1}{2} u^T M u$ for some symmetric matrix $M.$
Here $M$ is learned.
Linear potentials give the translations.
\item Activation: Set $c(u) = a^T \sigma(u)$ where $\sigma$ acts component-wise and $a \in \R^{n}$ is learned.
\item Gradient: Let $c(u) = a^T \sigma(W u +b)$ where $W \in \R^{m n}$ and $a,b \in \R^m$ are learned.
\end{itemize}

Let $L(x,y,z) = (y, -x, z-y\cdot x),$ a strict contactomorphism since $L^*\alpha = d(z-y x) + x dy = \alpha$ projects to $L^{\tiny{\mbox{symp}}}$ under $(x,y,z) \mapsto (x,y).$
Define
\begin{eqnarray*}
  A_{\lambda,c}(x,y,z) &:= & \left(x,\lambda(x)y+z\nabla\lambda(x)+\nabla c(x),\,\lambda(x)z+c(x)\right),\\
  B_{\lambda,c}(x,y,z) &:=& L^{-1}\circ A_{\lambda,c}\circ L \\
  &= &\left(\lambda(y) x - v, y, \lambda(y) z + c(y) - yv \right)
\end{eqnarray*}
where $v = (z - x y) \nabla \lambda (y) + \nabla c(y).$
From $d(\lambda z+c)=\lambda\,dz+z\,d\lambda+dc$ and $L^*\alpha=\alpha$ we get $A_{\lambda,c}^* \alpha = \lambda(x) \alpha $ and $B_{\lambda,c}^* \alpha = \lambda(y) \alpha.$
If we set $\lambda = 1,$ these project to the analogous layers from SympNN.

\begin{definition}[Contact Neural Networks]
A ContNN is a finite composition of $A_{e^\rho,c}$ and $B_{e^\rho,c}.$ Each layer has its own scalar networks $\rho,c$ of the form
\begin{equation}
\label{eq:scalarNN}
  f(u)=a_0+\sum_{i=1}^m a_i\,\sigma(k_i\cdot u+b_i),\qquad
  u,k_i\in\R^n,\quad
  a_0,a_i,b_i\in\R.
\end{equation}
\end{definition}
We learn $\lambda$ as $e^\rho$ to ensure the conformal factor is positive.
The \emph{width} of the \emph{scalar neural network} (\ref{eq:scalarNN}) is $m$ and the \emph{depth} of the ContNN is the number of factors in the finite composition.
The width and depth, like the activation, are part of ContNN's architecture.
The combined process of \emph{backpropagation} and optimization trains the learnable parameters, known as \emph{weights} $k_i, a_i$ and \emph{biases} $b_i, a_0.$

To prove our approximation theorem, we need only consider special cases of the two layers:
\begin{eqnarray}
\label{eq:layers}
  A_{e^\rho,0}(x,y,z)&=& \left(x,e^{\rho(x)}(y+z\nabla\rho(x)),e^{\rho(x)}z \right),\\
\notag
  B_{1,g}(x,y,z)&=&\left(x-\nabla g(y),y,z+g(y)-y\cdot\nabla g(y)\right).
\end{eqnarray}
Note that we only need to learn $\rho$ or $g$ at each layer.
And since the width can be 1, $\rho$ or $g$ are of the form $a_0 + a_1 \sigma (k u + b)$ with only $n+3$ parameters.

\subsection{Relations to existing work}

With just one hidden unit per layer, compositions of~\eqref{eq:layers} approximate every smooth coorientation-preserving contactomorphism of $\R^{2n+1}$ in $C^r$ on compact sets (Theorem~\ref{thm:main}).
Every choice of the $n+3$ parameters per layer gives a global contactomorphism.
Kevrekidis~\cite[Prop.~3.1 and Thm.~4.4]{kev} does not claim universality for this restricted pair of neural layers.

ContNN permits $z$-dependent momentum updates, unavailable in SympNets~\cite{JZZTK}, and spatially varying conformal factors, which CSympNet-ID~\cite{gong} and CoSynFlow~\cite{xu} exclude.

The variational characterization of Vermeeren et~al.~\cite[Thm.~3]{vbs} supplies no neural parameterization.
No corresponding $C^r$ density result is stated for the Li\'enard integrators of Zadra et~al.~\cite{zbs} or the learned contact transformations of Testa et~al.~\cite{gcf}.

\section{Applications}
\label{sec:applications}

[To appear in version 2 of preprint]

\section{Conventional proof of Theorem~\ref{thm:main}}
\label{sec:details}

\subsection{Outline of the proof}

In Section \ref{sec:inputs} we state the two external results used in the proof.
The Geiges result is very well-known in the contact/symplectic geometry community, while the Pinkus result is reasonable well-known among some in the machine learning community.
In Section \ref{sec:common} we prove two standard calculus facts. 
In Section \ref{sec:models} we introduce the subgroup $\Gamma$ of contactomorphisms generated by three specific types of contactomorphisms.

One direction is fairly easy.
The equation $\phi^*\alpha=\lambda\alpha$ only involves first derivatives, so it survives a $C^1$ limit, as long as the limit is a diffeomorphism. We do this in Lemmas \ref{lem:contact} and \ref{lem:necessary}.
The other direction is more involved.

Suppose $\phi$ is the contactomorphism we want to approximate.
In Lemma \ref{lem:path} we use Geiges' contact disk theorem to construct, for a given closed ball $K,$ a  contact isotopy $\psi_t,$ such that  $\psi_1|_K = \phi |_K$ and $\psi_0 = Id.$ 

 At each time $t,$ we use Pinkus' scalar approximation to approximate the Hamiltonian of $\psi_t$ by a finite linear combination of the Hamiltonians of conjugated Reeb translations (Lemmas~\ref{lem:flows}-\ref{lem:span}).
 [In this article the Reeb translation is simply flowing along the  $\partial_z$-vector field. In contact geometry, the generalized Reeb flow is a fundamental object of study.]
 
 Unfortunately, we can't just use the contact isotopy generated by this linear combination,  as the associated flow might not even be complete. Instead we use elements in $\Gamma$ to approximate $\psi_1$ via a concatenation over short time intervals. Here an estimate of the error is required: the number of errors in approximation increases with the length of the concatenation, however, the decreasing size of the error more than offsets this. This is established in Lemmas \ref{lem:firststep}-\ref{lem:endpoint}.
 
Finally, in Lemma~\ref{lem:neural}, we approximate each factor of the element of $\Gamma$ by width-one layers. The activation $\sigma$ does not appear until this step.

\subsection{Notation and two external results}
\label{sec:inputs}

\begin{notation}
\label{def:norms}
We write $N=2n+1,$ $p=(x,y,z)\in\R^N.$
A ball $K$ is closed with positive radius.
For a map defined on a neighborhood of a compact set $B$ in Euclidean space put
\[
  \|f\|_{C^k(B)}=\max_{|\beta|\le k}\sup_{p\in B}|D^\beta f(p)|.
\]
If $B\subset\R^d,$ then $\beta\in\N_0^d$ is a multi-index, $|\beta|=\sum_{i=1}^d\beta_i,$ and $D^0f=f.$
Convergence in $C^k_{\rm loc}$ means convergence in these norms on every compact set.
\end{notation}

\begin{external}[Contact disk theorem and isotopy extension]
\label{ext:disk}
Let $j_0,j_1$ be smooth coorientation-preserving contact embeddings
of a neighborhood of the closed unit ball
$B_{\rm st}\subset\R^N$ into $\R^N.$
There is an ambient contact isotopy $\psi_t$ such that
$\psi_1\circ j_0=j_1$ on $B_{\rm st}.$
\end{external}
\begin{proof}
Geiges~\cite[Theorem~2.6.7 and Remark~2.6.8,
pp.~85--86]{Geiges} establishes the isotopy of contact
embeddings and its extension to an ambient contact isotopy.
His convention $dz+x\cdot dy$ agrees with ours under
the orthogonal change of coordinates
$(x,y,z)\mapsto(-y,x,z).$
\end{proof}

\begin{external}[Scalar approximation with derivatives]
\label{ext:pinkus}
For positive integers $d,m,$ the linear span of the functions
\[
  p\mapsto e^{\ell\cdot p},\qquad \ell\in\R^d,
\]
is dense in $C^m(\R^d)$ in the $C^m_{\rm loc}$ topology.
\end{external}
\begin{proof}
In Pinkus~\cite{Pinkus},
\href{https://pinkus.net.technion.ac.il/files/2021/02/acta.pdf\#page=21}
{Theorem~4.1, p.~163}, take $\tau(t)=e^t$ and take
the family of all multi-indices of order $m.$
His approximating functions $\tau(\ell\cdot p-\theta)$
become
\[
  e^{\ell\cdot p-\theta}=e^{-\theta}e^{\ell\cdot p},
\]
so their linear span is precisely the one in our statement.
\end{proof}

\subsection{Two elementary calculus lemmas}
\label{sec:common}

\begin{definition}
\label{def:ham}
A \emph{contact isotopy} $\psi_t$ is a smooth family of contactomorphisms with $\psi_0=\mathrm{id}.$
The \emph{generating contact vector field} and \emph{contact Hamiltonian} are
\[
  X_t=\dot\psi_t\circ\psi_t^{-1},\qquad
  H_t=\alpha(X_t).
\]
Thus $\dot\psi_t(p)=X_t(\psi_t(p)).$
For a smooth function $H$ set
\begin{equation}
\label{eq:field}
  X_H=(-H_y,\ H_x+yH_z,\ H-y\cdot H_y),
\end{equation}
where $H_x,H_y$ are gradients.
As in Section~\ref{sec:background}, $F^*\alpha=\lambda_F\alpha$ defines the conformal factor.
\end{definition}

\begin{lemma}[Composition on compact sets]
\label{lem:leancomp}
Let $k\ge0$ and $u_j\to u$ in $C^k(K),$ with all maps defined near $K.$
If $g_j\to g$ in $C^k(B)$ on a ball containing $u(K)$ in its interior, then $g_j\circ u_j\to g\circ u$ in $C^k(K).$
For each $M>0$ there is a constant $C,$ depending only on $M,k$ and the dimensions, such that for $C^k$ maps $f,v$
\[
  \|f\circ v\|_{C^k(K)}\le C\|f\|_{C^k(B)}
  \quad\text{if }v(K)\subset B,\quad
  \sup_K |D^\beta v|\le M\quad(1\le|\beta|\le k).
\]
\end{lemma}
\begin{proof}
Each component of $D^\beta(f\circ v)$ is a sum of products with exactly one factor $(D^\gamma f_i)\circ v$ and the other factors derivatives of components of $v$ of positive order, all orders at most $|\beta|.$
This holds for $|\beta|=0.$
The product and chain rules preserve this form under further differentiation.
This proves the description and the bound by induction.

Eventually $u_j(K)\subset B$ since $u(K)$ has positive distance from the complement of $B.$
We apply the bound to $f=g_j-g$ and $v=u_j,$ whose derivatives are uniformly bounded.
For $g\circ u_j$ the same products converge uniformly because each derivative of $g$ is uniformly continuous on $B$ and each derivative of $u_j$ converges uniformly.
\end{proof}

\begin{lemma}[Contact Hamiltonians in coordinates]
\label{ext:field}
For the isotopy in Definition~\ref{def:ham} we have $X_t=X_{H_t}.$
The correspondence $H\mapsto X_H$ is linear and on every ball $B$ satisfies
\[
  \|X_H-X_J\|_{C^r(B)}\le C_{B,r}\|H-J\|_{C^{r+1}(B)} .
\]
If $F$ is a smooth contactomorphism with $\lambda_F>0,$ the Hamiltonian of $F^{-1}\circ\psi_t\circ F$ is $(H_t\circ F)/\lambda_F.$
\end{lemma}
\begin{proof}
We fix $t$ and put $P_h=\psi_{t+h}\circ\psi_t^{-1}.$
At $h=0$ this map is the identity and its derivative in $h$ is $X_t=(a,b,c).$
Write $P_h=(A_h,B_h,C_h).$
Differentiate $dC_h-B_h\cdot dA_h=\lambda_{P_h}\alpha$ at zero to get
\[
  dc-b\cdot dx-y\cdot da=k\alpha,\qquad
  dH_t=d(c-y\cdot a)=b\cdot dx-a\cdot dy+k\alpha .
\]
Here $d$ is the spatial differential and $k=\partial_h\lambda_{P_h}|_0.$
The factor is smooth since it is the pullback evaluated on $\partial_z.$
The $dz$ coefficient gives $k=(H_t)_z.$
Comparing the coefficients of $dy$ and $dx,$ and using $c=H_t+y\cdot a,$ gives~\eqref{eq:field}.
The product rule gives the bound since the only variable coefficients are the $y_i,$ bounded on $B.$

For conjugation, the chain rule gives the generating field $DF^{-1}_{F(p)}X_t(F(p)).$
Evaluate $\alpha_p$ on it using the identity $\alpha_p(DF^{-1}_{F(p)}w)=\alpha_{F(p)}(w)/\lambda_F(p).$
This gives the stated Hamiltonian.
\end{proof}

\subsection{The three model maps and their compositions}
\label{sec:models}

\begin{definition}[The three generators and their compositions]\label{def:gamma}
For $w,b\in\R^n$ and $a,h\in\R$ put
\begin{equation}\label{eq:basicmaps}
\begin{aligned}
 D_w(x,y,z)&=\big(x,e^{w\cdot x}(y+wz),e^{w\cdot x}z\big),\\
 Q_{b,a}(x,y,z)&=\big(x+a(b\cdot y)b,y,z+\tfrac a2(b\cdot y)^2\big),\\
 R_h(x,y,z)&=(x,y,z+h).
\end{aligned}
\end{equation}
Let $\Gamma$ consist of all finite compositions of these maps, including the identity.
The parameters of the factors are independent.
The maps in this definition are independent of the activation.
\end{definition}

\begin{lemma}[The model maps]\label{lem:generators}
The maps in~\eqref{eq:basicmaps} are smooth contactomorphisms.
More precisely,
\[
 D_w=A_{\exp(w\cdot x),0},\qquad
 Q_{b,a}=B_{1,-a(b\cdot y)^2/2},\qquad R_h=B_{1,h}.
\]
Their factors are $e^{w\cdot x},1,1$, respectively.
Their inverses are $D_{-w},Q_{b,-a},R_{-h}$.
Consequently $\Gamma$ is a group.
\end{lemma}
\begin{proof}
In~\eqref{eq:layers} we first set $\rho(x)=w\cdot x$.
Then $\nabla\rho=w$, giving $D_w$.
For $g(y)=-a(b\cdot y)^2/2$ we have
\[
 \nabla g=-a(b\cdot y)b,\qquad
 g-y\cdot\nabla g=\tfrac a2(b\cdot y)^2,
\]
which gives $Q_{b,a}$.
Taking $g=h$ constant gives $R_h$.
Here we use the layer formulas with arbitrary smooth potentials.
For the pullbacks, direct substitution gives
\[
\begin{aligned}
 D_w^*\alpha
 &=d(e^{w\cdot x}z)-e^{w\cdot x}(y+wz)\cdot dx=e^{w\cdot x}\alpha,\\
 Q_{b,a}^*\alpha
 &=dz+a(b\cdot y)b\cdot dy-y\cdot dx-a(y\cdot b)b\cdot dy=\alpha .
\end{aligned}
\]
Also $R_h^*\alpha=\alpha$.
Since $Q_{b,a}$ and $R_h$ fix $y$, we have $Q_{b,-a}\circ Q_{b,a}=R_{-h}\circ R_h=\mathrm{id}$.
Writing $(x',y',z')=D_w(x,y,z)$, we have $x'=x$, $y'-wz'=e^{w\cdot x}y$ and $z'=e^{w\cdot x}z$.
Hence $D_{-w}\circ D_w=\mathrm{id}$.
The inverse of any finite composition of the generators is therefore in $\Gamma$.
\end{proof}

\begin{definition}[Conjugated Reeb translations and their span]\label{def:conjugate}
For $v,w,b\in\R^n$, $a,h\in\R$, put
\[
 F=D_{-v}\circ Q_{b,a}\circ D_w,\qquad
 T_{F,h}=F^{-1}\circ R_h\circ F,\qquad Y_w=e^{w\cdot x}(y+wz).
\]
Allowing all parameters of $F$ to vary independently in each summand, set
\begin{equation}\label{eq:gf}
 G_F(x,y,z)=\exp\big((v-w)\cdot x+a(v\cdot b)b\cdot Y_w\big),
 \qquad
 \mathcal H=\operatorname{span}_{\R}\{G_F\},\qquad
 \mathcal S=\overline{\mathcal H}^{\,C^{r+1}_{\rm loc}} .
\end{equation}
Thus $\mathcal H$ consists of finite sums $\sum_i c_iG_{F_i}$, $c_i\in\R$.
Equivalently, $H\in\mathcal S$ if and only if for each ball $B$ and each $\eta>0$ there is such a sum satisfying $\|H-\sum_i c_iG_{F_i}\|_{C^{r+1}(B)}<\eta$.
\end{definition}

\subsection{The layers and the necessary condition}
\label{sec:regular}
\begin{lemma}[Layers and their inverses]
\label{lem:contact}
Let $\lambda,c\in C^{r+1}(\R^n)$ with $\lambda>0.$
The maps $A_{\lambda,c}$ and $B_{\lambda,c}$ of Section~\ref{sec:ContNN} are $C^r$ contactomorphisms with conformal factors $\lambda(x)$ and $\lambda(y),$ respectively.
Their inverses are $A_{1/\lambda,-c/\lambda}$ and $B_{1/\lambda,-c/\lambda}.$
For any two contactomorphisms $P,Q,$ we have
\begin{equation}
\label{eq:factor}
  \lambda_{P\circ Q}=(\lambda_P\circ Q)\lambda_Q .
\end{equation}
In particular, every ContNN preserves the coorientation.
\end{lemma}
\begin{proof}
Recall from Section~\ref{sec:background} that a contactomorphism $P$ satisfies $P^*\alpha=\lambda_P\alpha.$
If we write $P(x,y,z)=(x',y',z'),$ then $P^*\alpha=dz'-y'\cdot dx'.$
For $P=A_{\lambda,c}$ we have $x'=x,$ and $\lambda,c$ are functions of $x$ only.
So the terms with $d\lambda$ and $dc$ cancel:
\[
  dz'-y'\cdot dx' =\lambda\,dz+z\,d\lambda+dc -\lambda y\cdot dx-z\,d\lambda-dc =\lambda\alpha.
\]
Similarly, for $L(x,y,z)=(y,-x,z-y\cdot x)$ we get $L^*\alpha=d(z-y\cdot x)+x\cdot dy=\alpha.$

Equation~\eqref{eq:factor} is just the chain rule $(P\circ Q)^*=Q^*P^*,$ since
\[
  (P\circ Q)^*\alpha=Q^*(\lambda_P\alpha) =(\lambda_P\circ Q)\lambda_Q\alpha .
\]
We apply it to $B_{\lambda,c}=L^{-1}\circ A_{\lambda,c}\circ L.$
Since $L$ and $L^{-1}$ are strict and the first coordinate of $L$ is $y,$ the conformal factor of $B_{\lambda,c}$ is $\lambda(y).$

For the inverses, we compute the composition $A_{\mu,d}\circ A_{\lambda,c}$ of two $A$ layers.
The last coordinate is $\mu\lambda z+\mu c+d,$ and the middle coordinate is
\[
  \mu(\lambda y+z\nabla\lambda+\nabla c) +(\lambda z+c)\nabla\mu+\nabla d =\mu\lambda y+z\nabla(\mu\lambda)+\nabla(\mu c+d).
\]
In other words, the composition is another $A$ layer:
\begin{equation}
\label{eq:composeA}
  A_{\mu,d}\circ A_{\lambda,c}=A_{\mu\lambda,\mu c+d}.
\end{equation}
If $\mu=1/\lambda$ and $d=-c/\lambda,$ then composing in either order gives $A_{1,0},$ which is the identity.
Conjugating by $L$ gives the inverse of $B_{\lambda,c}.$

As for the smoothness, $1/\lambda$ and $c/\lambda$ are $C^{r+1}$ because $\lambda>0.$
The formulas for the layers and their inverses use at most one derivative of these functions, so the maps are $C^r.$
Finally, the layers of a ContNN have $\lambda=e^\rho>0,$ and by~\eqref{eq:factor} the conformal factor stays positive when we compose them.
\end{proof}

\begin{lemma}[Necessity]
\label{lem:necessary}
If a smooth diffeomorphism $\phi$ can be $C^r$-approximated by ContNNs on every closed ball, then $\phi$ is a coorientation-preserving contactomorphism.
\end{lemma}
\begin{proof}
Fix a point $p$ and choose ContNNs $P_j$ which converge to $\phi$ in $C^r$ on a ball around $p,$ with the norm from Notation~\ref{def:norms}.
Since $r\ge1,$ both $P_j(p)\to\phi(p)$ and $DP_j(p)\to D\phi(p).$
The pullback of $\alpha$ at $p$ only depends on these two things, so
\[
  (P_j^*\alpha)_p=\lambda_{P_j}(p)\alpha_p \longrightarrow(\phi^*\alpha)_p .
\]
Let $\lambda(p):=(\phi^*\alpha)_p(\partial_z).$
If we evaluate both sides on $\partial_z,$ we see that the positive numbers $\lambda_{P_j}(p)$ converge to $\lambda(p),$ so $\lambda(p)\ge0.$
Thus $(\phi^*\alpha)_p=\lambda(p)\alpha_p.$

We still have to rule out $\lambda(p)=0.$
In this case $\alpha_{\phi(p)}$ would vanish on the image of $D\phi_p.$
But $\phi$ is a diffeomorphism, so this image is the whole tangent space, and $\alpha_{\phi(p)}(\partial_z)=1.$
Thus $\lambda(p)>0.$
Since $p$ was arbitrary, $\phi^*\alpha=\lambda\alpha$ with $\lambda>0$ everywhere.
\end{proof}

\subsection{A contact isotopy near the given ball}
\label{sec:trajectory}

To use Hamiltonians, we need to connect $\phi$ to the identity through contactomorphisms.
We only need the isotopy to end at $\phi$ on a neighborhood of $K,$ which lets us use the contact disk theorem.

\begin{lemma}[Existence of the contact isotopy]
\label{lem:path}
Let $\phi$ be a smooth coorientation-preserving contactomorphism of $\R^N$ and let $K$ be a closed ball.
There is a smooth contact isotopy $(\psi_t)_{t\in\R}$ such that $\psi_1=\phi$ on a neighborhood of $K.$
Moreover, we can choose it so that $\psi_t=\mathrm{id}$ for $t\le0$ and $\psi_t=\psi_1$ for $t\ge1.$
\end{lemma}
\begin{proof}
For $s>0,$ define
\[
  j_0(x,y,z):=(sx,sy,s^2z),\qquad
  j_1:=\phi\circ j_0.
\]
These are both smooth contact embeddings of $\R^N,$ because $j_0^*\alpha=s^2\alpha$ and $j_1^*\alpha=(\lambda_\phi\circ j_0)s^2\alpha.$
The inverse $j_0^{-1}(x,y,z)=(x/s,y/s,z/s^2)$ shrinks the bounded set $K$ to the origin as $s\to\infty.$
So we can fix an $s$ large enough that $K\subset j_0(\operatorname{int}B_{\rm st}).$

External result~\ref{ext:disk} applied to $j_0,j_1$ gives a contact isotopy $\widetilde\psi_t$ with $\widetilde\psi_1\circ j_0=\phi\circ j_0$ on $B_{\rm st}.$
This says that $\widetilde\psi_1=\phi$ on the open set $j_0(\operatorname{int}B_{\rm st}),$ which contains $K.$
The inverses $\widetilde\psi_t^{-1}$ are also a smooth family, since the map $(t,p)\mapsto(t,\widetilde\psi_t(p))$ has invertible derivative and its inverse is $(t,q)\mapsto(t,\widetilde\psi_t^{-1}(q)).$

All that is left is to reparameterize time so that the isotopy is constant outside of $[0,1].$
Choose a smooth function $\rho\ge0$ which is supported in $(0,1)$ and has integral one.
For example, normalize $\exp(-1/((s-1/4)(3/4-s)))$ on $(1/4,3/4)$ and extend it by zero.
Let $\theta(t):=\int_{-\infty}^t\rho(s)\,ds.$
Then $\psi_t:=\widetilde\psi_{\theta(t)}$ is smooth for all $t\in\R$ and has the properties we want.
\end{proof}

\subsection{Hamiltonians of conjugated Reeb translations}
\label{sec:densitydetails}

In this subsection we show that every smooth function is in the space $\mathcal S$ of Definition \ref{def:conjugate}.
We start by checking that the functions $G_F$ from equation (\ref{eq:gf}) really are the Hamiltonians of the flows $h \mapsto T_{F,h}$ in
 Definition \ref{def:conjugate}.

\begin{lemma}[Conjugated Reeb translations]
\label{lem:flows}
For each $F$ in Definition~\ref{def:conjugate}, the contact vector field $X_{G_F}$ of~\eqref{eq:field} is complete.
Its time-$h$ flow is $T_{F,h},$ which is in $\Gamma$ for every $h\in\R.$
\end{lemma}
\begin{proof}
Recall from Definition~\ref{def:gamma} that $\Gamma$ is the set of finite compositions of the maps $D_w,Q_{b,a},R_h.$
It contains $F$ and, by Lemma~\ref{lem:generators}, also $F^{-1}.$
So it contains $T_{F,h}=F^{-1}\circ R_h\circ F$ for all $h.$

The Reeb vector field of $\alpha=dz-y\cdot dx$ is $\partial_z,$ since $\alpha(\partial_z)=1$ and $d\alpha(\partial_z,\cdot)=0.$
Its flow is $R_h$ and its Hamiltonian is the constant $1.$
By Lemma~\ref{ext:field}, the Hamiltonian of the conjugated flow $T_{F,h}$ is $1/\lambda_F.$

To compute $\lambda_F,$ we follow a point through the three maps in $F=D_{-v}\circ Q_{b,a}\circ D_w.$
The second coordinate of $D_w$ is $Y_w=e^{w\cdot x}(y+wz),$ so the first coordinate of $Q_{b,a}\circ D_w$ is $X:=x+a(b\cdot Y_w)b.$
Since $Q_{b,a}$ is strict, equation~\eqref{eq:factor} gives
\[
  \lambda_F=e^{-v\cdot X}\cdot1\cdot e^{w\cdot x}, \qquad
  \lambda_F^{-1} =\exp\big((v-w)\cdot x+a(v\cdot b)b\cdot Y_w\big)=G_F .
\]
So $T_{F,h}$ is generated by $X_{G_F},$ again by Lemma~\ref{ext:field}.
This vector field does not depend on time, and $T_{F,h}$ is defined for all real $h,$ which means the vector field is complete.
\end{proof}

We prove that linear combinations of the Hamiltonians $G_F$ approximate all smooth Hamiltonians in two steps.

Recall $w \in \R^n$ is a parameter in specifying $F.$
For fixed $w,$ $G_F$ only depends on $x$ and $y+wz,$ but not $y,z$ independently.
In Lemma \ref{lem:firstspan} we  approximate all Hamiltonians with this dependence.
In Lemma \ref{lem:span} we allow $w$ to vary between the summands to show all smooth Hamiltonians can be approximated.

\begin{lemma}[Approximation for fixed $w$]
\label{lem:firstspan}
Fix $w\in\R^n.$
Let $Y_w=e^{w\cdot x}(y+wz)$ and $\mathcal S=\overline{\mathcal H}^{\,C^{r+1}_{\rm loc}}$ be as in Definition~\ref{def:conjugate}.
For every smooth $f\colon\R^{2n}\to\R,$ the function $(x,y,z)\mapsto f(x,Y_w)$ is in $\mathcal S.$
Moreover, the approximating linear combinations can be chosen with the same $w$ in every summand.
\end{lemma}
\begin{proof}
We first show that $\mathcal S$ contains the exponential $e^{u\cdot x+d\cdot Y_w}$ for all $u,d\in\R^n.$
There are three cases.

If $(u+w)\cdot d\ne0,$ then we set
\[
  v=u+w,\qquad
  b=d,\qquad
  a=1/((u+w)\cdot d)
\]
in equation~\eqref{eq:gf}, and $G_F$ is exactly this exponential.

If $d\ne0$ but $(u+w)\cdot d=0,$ then we are dividing by zero, so we perturb $u$ to $u+\epsilon d.$
The denominator is now $\epsilon|d|^2\ne0,$ and we are back in the first case.
Let $\epsilon\to0.$
The exponential is smooth in all of its variables and parameters, so all its derivatives in $(x,y,z)$ converge uniformly on compact sets.
Since $\mathcal S$ is closed, it contains the limit.

If $d=0,$ then we can simply set $a=0$ and $v=u+w.$

Next we apply External result~\ref{ext:pinkus} in dimension $2n$ with $m=r+1.$ 
So there are finite linear combinations of the functions $e^{u\cdot x+d\cdot Y}$ which converge to $f(x,Y)$ in $C^{r+1}_{\rm loc}.$
By Lemma~\ref{lem:leancomp}, they still converge after we compose with the fixed smooth map $(x,y,z)\mapsto(x,Y_w).$
The first part of the proof shows that these combinations are in $\mathcal S,$ and thus so is their limit.
\end{proof}

\begin{lemma}[Approximation for all smooth Hamiltonians]
\label{lem:span}
Let $H$ be a smooth function on $\R^N.$
For every closed ball $B$ and $\eta>0,$ there are finitely many maps $F_i$ as in Definition~\ref{def:conjugate} and real numbers $c_i$ such that
\[
  \left\|H-\sum_i c_iG_{F_i}\right\|_{C^{r+1}(B)}<\eta .
\]
\end{lemma}
\begin{proof}
The lemma says that $H\in\mathcal S,$ where $\mathcal S$ is the closed linear span in~\eqref{eq:gf}.
We show that $\mathcal S$ contains the exponential of every linear function on $\R^N,$ and then use External result~\ref{ext:pinkus} again.

Fix $u,d\in\R^n$ and $s\in\R.$
Suppose first that $d\ne0.$
Set $w:=sd/|d|^2,$ which is chosen so that $d\cdot w=s,$ and apply Lemma~\ref{lem:firstspan} to the smooth function
\[
  f(x,Y):=\exp\big(u\cdot x+e^{-w\cdot x}d\cdot Y\big).
\]
When we plug in $Y_w=e^{w\cdot x}(y+wz),$ the factors $e^{\pm w\cdot x}$ cancel and we get
\[
  f(x,Y_w)=\exp\big(u\cdot x+d\cdot y+(d\cdot w)z\big) =\exp(u\cdot x+d\cdot y+sz).
\]
Now suppose $d=0.$
Take nonzero $d_j\to0$ while keeping $u,s$ fixed.
The corresponding $w_j$ can blow up, but this does not matter because $w_j$ no longer appears in the function $e^{u\cdot x+d_j\cdot y+sz}.$
These functions converge to $e^{u\cdot x+sz}$ with all derivatives on compact sets, so the limit is in $\mathcal S.$

Thus $\mathcal S$ contains the exponential of every linear function on $\R^N.$
External result \ref{ext:pinkus} in dimension  $N=2n+1$ with $m = r+1$ implies that $H\in\mathcal S.$
The finite sum on $B$ is then just the definition of the closure.
\end{proof}

\subsection{From Hamiltonians to finite compositions}
\label{sec:moving}

At each time $t,$ we can now approximate the Hamiltonian $H_t$ by a sum $J=\sum_i c_iG_{F_i}.$
We know the flow of each term $c_iG_{F_i}$ explicitly, but not the flow of the sum.

\begin{notation}[Moving coordinates]
\label{def:moving}
Let $\psi_t$ be any contact isotopy such that $\psi_t$ and $\psi_t^{-1}$ are smooth on an open time interval containing $[0,1].$
Write $X_t=X_{H_t}$ as in Definition~\ref{def:ham}.
For $c_1,\ldots,c_\ell\in\R$ and maps $F_1,\ldots,F_\ell$ from Definition~\ref{def:conjugate}, define
\begin{equation}
\label{eq:trial}
  J:=\sum_{i=1}^\ell c_iG_{F_i},\qquad
  P_h:=T_{F_\ell,hc_\ell}\circ\cdots\circ T_{F_1,hc_1},\qquad
  E_{s,h}:=\psi_{s+h}^{-1}\circ P_h\circ\psi_s.
\end{equation}
\end{notation}

We think of $P_h$ as our guess for how the isotopy moves points from time $s$ to time $s+h.$
The map $E_{s,h}$ is this guess written in the coordinates given by $\psi_s$ at time $s$ and $\psi_{s+h}$ at time $s+h.$
If the guess were perfect, meaning $P_h=\psi_{s+h}\circ\psi_s^{-1},$ then $E_{s,h}$ would be the identity.
So the distance from $E_{s,h}$ to the identity measures the error of one step.

\begin{lemma}[Derivatives at time zero]
\label{lem:firststep}
For the maps in~\eqref{eq:trial}, we have $P_h\in\Gamma,$ $P_0=E_{s,0}=\mathrm{id}$ and
\begin{equation}
\label{eq:errorfield}
  \partial_hP_h\big|_{h=0}=X_J,\qquad
  \partial_h E_{s,h}(p)\big|_{h=0} =\big(D\psi_s(p)\big)^{-1}\big[(X_J-X_s)(\psi_s(p))\big].
\end{equation}
\end{lemma}
\begin{proof}
By Lemma~\ref{lem:flows}, each factor of $P_h$ is in $\Gamma$ and has derivative $c_iX_{G_{F_i}}$ at $h=0.$
If $A_h$ and $B_h$ are two families of maps with $A_0=B_0=\mathrm{id},$ then
\[
  \left.\partial_h(A_h\circ B_h)(p)\right|_{h=0} =\dot A_0(p)+DA_0(p)\dot B_0(p)=\dot A_0(p)+\dot B_0(p).
\]
So the derivatives of the factors just add.
By induction on the number of factors and the linearity of $H\mapsto X_H$ in~\eqref{eq:field}, this proves the first identity.

For the second identity, we differentiate $\psi_{s+h}\circ E_{s,h}=P_h\circ\psi_s$ at $h=0$ and get
\[
  X_s(\psi_s(p))+D\psi_s(p)\,\partial_hE_{s,h}(p)\big|_{h=0} =X_J(\psi_s(p)).
\]
Now solve for $\partial_hE_{s,h}(p)|_{h=0}.$
\end{proof}

We next show that the error of one step can be made small compared to the length $h$ of the step.
This is what we need, since there are about $1/h$ steps.

\begin{lemma}[A uniform estimate for small $h$]
\label{lem:stepsize}
Suppose $H_t\in\mathcal S$ for each $0\le t\le1,$ where $\mathcal S$ is the closed span in~\eqref{eq:gf}.
Given a ball $B$ and $\eta>0,$ there are finitely many families $P_h$ of the form~\eqref{eq:trial} and an $h_0>0$ such that for every $s\in[0,1]$ one of these families satisfies
\[
  \|\psi_{s+h}^{-1}\circ P_h\circ\psi_s-\mathrm{id}\|_{C^r(B)} \le\eta h\qquad(0<h<h_0,\ s+h\le1).
\]
\end{lemma}
\begin{proof}
We first find a good $P_h$ at a single time $t.$
Let $B'$ be a ball which contains $\psi_t(B)$ in its interior.
Consider the formula for $\partial_hE_{t,h}|_{h=0}$ in~\eqref{eq:errorfield}.
\begin{itemize}
\item Lemma~\ref{ext:field} bounds the $C^r(B')$ norm of $X_J-X_t$ by a constant times the $C^{r+1}(B')$ norm of $J-H_t.$
\item Composing with the fixed map $\psi_t$ is a bounded operation from $C^r(B')$ to $C^r(B)$ by Lemma~\ref{lem:leancomp}.
\item Multiplying by the smooth matrix $(D\psi_t)^{-1}$ is bounded on $C^r(B)$ by the product rule.
\end{itemize}
Since $H_t\in\mathcal S,$ Definition~\ref{def:conjugate} lets us choose the finite sum $J$ as close to $H_t$ as we want.
We choose it so that $\|\partial_h E_{t,h}|_{h=0}\|_{C^r(B)}<\eta/2.$

Now fix this $J$ and its $P_h.$
We claim that they also work for all times $s$ near $t.$
The functions $D_p^\beta\partial_h E_{s,h}(p)$ with $|\beta|\le r$ are continuous in $(s,h,p),$ there are only finitely many of them, and $B$ is compact.
So there is a neighborhood $I_t$ of $t$ and a $b_t>0$ such that $\|\partial_h E_{s,h}\|_{C^r(B)}\le\eta$ whenever $s\in I_t$ and $|h|<b_t.$
Because $E_{s,0}=\mathrm{id},$ we can integrate this to get the estimate of the lemma for $s\in I_t$:
\[
  D_p^\beta(E_{s,h}-\mathrm{id})(p) =\int_0^h D_p^\beta\partial_a E_{s,a}(p)\,da .
\]

Finally, $[0,1]$ is compact, so it is covered by finitely many of the $I_t.$
Let $h_0$ be the smallest of the corresponding $b_t.$
\end{proof}

\begin{lemma}[Approximation along a contact isotopy]
\label{lem:endpoint}
Suppose $H_t\in\mathcal S$ for each $0\le t\le1,$ as in Lemma~\ref{lem:stepsize}.
Then for each $0\le\tau\le1,$ the map $\psi_\tau$ is a $C^r_{\rm loc}$ limit of products $W$ of the maps $T_{F,h}$ in Definition~\ref{def:conjugate}.
Moreover, $\psi_\tau^{-1}\circ W\to\mathrm{id}$ in $C^r_{\rm loc}.$
\end{lemma}
\begin{proof}
We first do the case $\tau=1.$
Fix a ball $K$ and choose a larger ball $B$ which contains the closed unit neighborhood of $K$ in its interior.
Suppose a map $u$ satisfies $\|u-\mathrm{id}\|_{C^r(K)}\le1$ in the norm of Notation~\ref{def:norms}.
Then $u(K)\subset B,$ and the derivatives of $u$ of positive order up to $r$ are bounded by $2.$
So by Lemma~\ref{lem:leancomp}, there is a single constant $C\ge1$ such that for all such $u,$
\begin{equation}
\label{eq:innermap}
  \|f\circ u\|_{C^r(K)}\le C\|f\|_{C^r(B)}.
\end{equation}

Let $0<\delta<1$ and apply Lemma~\ref{lem:stepsize} with $\eta=\delta/C.$
Choose an integer $m$ large enough that $h:=1/m<h_0,$ and divide $[0,1]$ into $m$ steps of length $h$ at the times $s_k:=kh.$
For each $0\le k<m,$ let $P_h^{(k)}$ be the product which Lemma~\ref{lem:stepsize} provides at $s=s_k.$
Define
\[
  E_k:=\psi_{s_{k+1}}^{-1}\circ P_h^{(k)}\circ\psi_{s_k},\qquad
  u_0:=\mathrm{id},\qquad
  u_{k+1}:=E_k\circ u_k .
\]
Thus $E_k$ is the error of step $k,$ and $u_k$ is the total error after $k$ steps.

We claim that $\|u_k-\mathrm{id}\|_{C^r(K)}\le k\delta h,$ which we prove by induction.
It is clear for $k=0.$
If it is true for some $k<m,$ then $k\delta h<1,$ so we can apply~\eqref{eq:innermap} to $u_k$ and get
\[
  \|u_{k+1}-u_k\|_{C^r(K)} =\|(E_k-\mathrm{id})\circ u_k\|_{C^r(K)} \le C\|E_k-\mathrm{id}\|_{C^r(B)}\le\delta h.
\]
The claim for $k+1$ follows from the triangle inequality.

When we write out $u_m,$ the maps $\psi_{s_k}$ and $\psi_{s_k}^{-1}$ in the middle cancel.
Since $\psi_0=\mathrm{id},$ this leaves
\[
  \psi_1\circ u_m=P_h^{(m-1)}\circ\cdots\circ P_h^{(0)}\in\Gamma .
\]
Let $W$ be this product.
Then $\psi_1^{-1}\circ W=u_m$ and $\|u_m-\mathrm{id}\|_{C^r(K)}\le\delta.$
As $\delta\to0,$ Lemma~\ref{lem:leancomp} implies that $W=\psi_1\circ u_m$ converges to $\psi_1.$

If $\tau<1,$ we use the same argument for the isotopy $t\mapsto\psi_{\tau t}.$
Its Hamiltonian is $\tau H_{\tau t},$ which is in $\mathcal S$ because $\mathcal S$ is a vector space.
\end{proof}

\subsection{Realization by width-one layers}
\label{sec:width}

It is only now that the neural nets enter the proof.
We have to approximate the model maps $D_w,$ $Q_{b,a}$ and $R_h$ by layers with a single hidden neuron.
We first show that we can trade width for depth.

\begin{lemma}[Composition of layers of the same type]
\label{lem:addition}
For all $f,g\in C^{r+1}(\R^n),$ we have
\begin{equation}
\label{eq:split}
  A_{e^f,0}\circ A_{e^g,0}=A_{e^{f+g},0},\qquad
  B_{1,f}\circ B_{1,g}=B_{1,f+g}.
\end{equation}
If $f$ is a scalar neural network of the form~\eqref{eq:scalarNN}, then $A_{e^f,0}$ and $B_{1,f}$ are each a finite composition of width-one layers in~\eqref{eq:layers}.
\end{lemma}
\begin{proof}
Both identities are special cases of~\eqref{eq:composeA}.
For the first, set $c=d=0,$ $\mu=e^f$ and $\lambda=e^g.$
For the second, set $\mu=\lambda=1,$ $d=f$ and $c=g$ to get $A_{1,f}\circ A_{1,g}=A_{1,f+g},$ and then conjugate by $L.$

Now let $f(u)=a_0+\sum_{i=1}^m a_i\sigma(k_i\cdot u+b_i).$
We split $f=\sum_{i=1}^m f_i$ into its hidden neurons, putting the output bias $a_0$ with the first one.
That is, $f_1(u):=a_0+a_1\sigma(k_1\cdot u+b_1)$ and $f_i(u):=a_i\sigma(k_i\cdot u+b_i)$ for $i>1.$
Applying~\eqref{eq:split} repeatedly gives one width-one layer for each $f_i.$
If $f$ is constant, we take $m=1$ and $a_1=0.$
\end{proof}

\begin{proposition}[A bound for one conjugated translation]
\label{prop:nine}
Consider the maps of Definitions~\ref{def:gamma} and~\ref{def:conjugate}.
The maps $D_w,$ $Q_{b,a}$ and $T_{F,h}$ are $C^r_{\rm loc}$ limits of networks with at most one, two and nine width-one layers, respectively.
The translation $R_h$ is itself a single width-one layer.
\end{proposition}
Note that nine layers is the bound for one conjugated translation, and not for the approximation of a general contactomorphism.
\begin{proof}
We need to produce the linear function $t$ and the quadratic function $t^2$ out of $\sigma.$
The idea is to zoom in on the graph of $\sigma$ at a point where neither $\sigma'$ nor $\sigma''$ vanishes, and use difference quotients.

Such a point exists.
Since $\sigma$ is nonaffine and $r+1\ge2,$ there is an interval on which $\sigma''$ is either always positive or always negative.
On this interval $\sigma'$ is strictly monotone, so there is a $c$ in it with $\sigma'(c)\sigma''(c)\ne0.$
For $\delta\ne0,$ define
\[
  L_\delta(t):=\frac{\sigma(c+\delta t)-\sigma(c)}{\delta\sigma'(c)},\qquad
  S_\delta(t):=\frac{\sigma(c+\delta t)+\sigma(c-\delta t)-2\sigma(c)} {\delta^2\sigma''(c)} .
\]
We claim that $L_\delta(t)\to t$ and $S_\delta(t)\to t^2$ in $C^{r+1}_{\rm loc}$ as $\delta\to0.$
Differentiating, we get
\[
  L_\delta'(t)=\frac{\sigma'(c+\delta t)}{\sigma'(c)},\qquad
  S_\delta''(t)=\frac{\sigma''(c+\delta t)+\sigma''(c-\delta t)} {\sigma''(c)}.
\]
These converge to $1$ and $2,$ uniformly on bounded intervals.
Since $L_\delta(0)=S_\delta(0)=S_\delta'(0)=0,$ we can integrate to get $L_\delta(t)\to t$ in $C^1_{\rm loc}$ and $S_\delta(t)\to t^2$ in $C^2_{\rm loc}.$
For the higher derivatives, each time we differentiate we pick up a factor of $\pm\delta,$ and $\sigma^{(j)}$ is bounded near $c.$
So on each bounded interval, the $j$-th derivative of $L_\delta$ is $O(|\delta|^{j-1})$ for $2\le j\le r+1,$ and the $j$-th derivative of $S_\delta$ is $O(|\delta|^{j-2})$ for $3\le j\le r+1.$
These go to zero, as they should, which proves the claim.
(When $r=1$ there is nothing to check for $S_\delta$ in this last step.)

Recall from Lemma~\ref{lem:generators} that $D_w$ has exponent $w\cdot x$ and $Q_{b,a}$ has potential $-a(b\cdot y)^2/2.$
For $D_w,$ we use a single $A$ layer with exponent $L_\delta(w\cdot x).$
This has the form~\eqref{eq:scalarNN} with $m=1,$ where the constant term is the output bias.
For $Q_{b,a},$ we use the potential $-aS_\delta(b\cdot y)/2.$
It is a sum of two width-one functions, so by~\eqref{eq:split} it takes two $B$ layers.
One has to be a little careful here: the two width-one functions need not converge separately, so we combine them with~\eqref{eq:split} before letting $\delta\to0.$

The exponents and the combined potentials converge in $C^{r+1}_{\rm loc}$ by Lemma~\ref{lem:leancomp}, so their gradients converge in $C^r_{\rm loc}.$
Applying the same lemma to the exponential, and the product rule to~\eqref{eq:layers}, we see that the layers converge to $D_w$ and $Q_{b,a}$ in $C^r_{\rm loc}.$

Now we count.
Both $F=D_{-v}\circ Q_{b,a}\circ D_w$ and $F^{-1}=D_{-w}\circ Q_{b,-a}\circ D_v$ need at most $1+2+1=4$ layers, and $R_h=B_{1,h}$ is one more.
So $T_{F,h}=F^{-1}\circ R_h\circ F$ needs at most $4+1+4=9.$
Since the model factors are fixed, Lemma~\ref{lem:leancomp} lets us pass to the limit in the composition.
\end{proof}

\begin{lemma}[Realization of a finite composition]
\label{lem:neural}
Every $W\in\Gamma$ is a $C^r_{\rm loc}$ limit of networks made of width-one layers of the two types in~\eqref{eq:layers}.
\end{lemma}
\begin{proof}
Write $W$ as a finite composition of maps from Definition~\ref{def:gamma} and fix a ball $K.$
Proposition~\ref{prop:nine} approximates each factor by width-one layers with activation $\sigma.$
Consider two successive factors, and choose a ball which contains the image of $K$ under the first one in its interior.
If we approximate the first factor on $K$ and the second factor on this ball, then the compositions converge by Lemma~\ref{lem:leancomp}.
The general case is by induction on the number of factors.
If there are no factors, then $W$ is the identity, which is a layer with zero potential.
\end{proof}

We can now put everything together.

\begin{proof}[Proof of Theorem~\ref{thm:main}]
Lemma~\ref{lem:contact} shows that every ContNN is a coorientation-preserving contactomorphism in $C^r.$
Lemma~\ref{lem:necessary} shows that any smooth diffeomorphism approximated by ContNNs is a coorientation-preserving contactomorphism.

For the other direction, let $\phi$ be a smooth coorientation-preserving contactomorphism.
Let $K$ be a ball containing the given compact set and fix $\varepsilon>0.$
Lemma~\ref{lem:path} gives a contact isotopy $\psi_t$ with $\psi_1=\phi$ on a neighborhood of $K,$ so all of their derivatives agree on $K$ as well.
By Lemma~\ref{lem:span} and~\eqref{eq:gf}, its Hamiltonian $H_t$ from Definition~\ref{def:ham} is in $\mathcal S$ for every $t.$
So we can apply Lemma~\ref{lem:endpoint} to get a $W\in\Gamma$ with $\|W-\phi\|_{C^r(K)}<\varepsilon/2.$
With this $W$ fixed, Lemma~\ref{lem:neural} gives a width-one network $P$ with $\|P-W\|_{C^r(K)}<\varepsilon/2.$
Therefore
\[
  \|P-\phi\|_{C^r(K)} \le\|P-W\|_{C^r(K)}+\|W-\phi\|_{C^r(K)}<\varepsilon ,
\]
and the same estimate holds on the given compact set inside $K.$
Since a width-one network is a special case of a ContNN, this proves the theorem both for general ContNNs and for the restricted ones.
\end{proof}

\section{Lean proof of Theorem~\ref{thm:main}}
\label{sec:lean}

The two listings beginning with \leanid{import ContNN} and \leanid{theorem paperTheorem} together give the complete file \leanid{Paper.lean}.
Its imports contain the proofs of the auxiliary lemmas.
The companion file \leanid{ContNNPaper.lean} combines all the modules into a single source with only Mathlib imports.

\subsection{External results from Mathlib}
The Lean proof uses the real Stone-Weierstrass result and results on convolutions, all formalized in Mathlib.

\begin{external}[Real Stone-Weierstrass]
\label{ext:stone}
Let $B$ be a compact subset of Euclidean space.
A real subalgebra of $C(B,\R)$ containing the constants and separating points is uniformly dense in $C(B,\R).$
\end{external}
\begin{proof}
Rudin~\cite{Rudin}, \href{https://www.math.toronto.edu/mpugh/Teaching/Mat1000/Rudin_SW.pdf\#page=4}{Theorem~7.32, p.~162}, requires an algebra that separates points and vanishes at no point.
The constant function $1$ supplies the latter condition.
\end{proof}

 \noindent\textit{Application in Lean.}
In Lean the corresponding \href{https://github.com/leanprover-community/mathlib4/blob/v4.24.0/Mathlib/Topology/ContinuousMap/StoneWeierstrass.lean\#L317-L324}{Mathlib theorem} applies to the algebra of finite (real) linear combinations of exponentials of linear functionals.
It contains $1,$ separates points and is closed under multiplication by the identity $e^\ell e^m=e^{\ell+m}.$

For the passage to derivatives, \leanid{ContNN.Density.smooth} first multiplies the function to be approximated by a smooth cutoff equal to one near the compact set.
Convolution with a normalized smooth bump approximates the resulting function and its derivatives.
For a fixed bump one can approximate the function uniformly on a larger compact set and differentiate the bump in the convolution.
Convolving an exponential of a linear functional with the bump merely rescales that exponential.
The formal proof uses Mathlib's \href{https://github.com/leanprover-community/mathlib4/blob/v4.24.0/Mathlib/Analysis/Calculus/BumpFunction/Convolution.lean\#L69-L75}{convolution estimate} and \href{https://github.com/leanprover-community/mathlib4/blob/v4.24.0/Mathlib/Analysis/Convolution.lean\#L939-L945}{differentiation theorem}.

\subsection{Correspondence between the formal and mathematical statements}

To establish that the formal theorem \texttt{ContactNN.paperTheorem} expresses precisely Theorem~\ref{thm:main}, we as humans confirmed the following four statements.

\begin{enumerate}

\item[\textbf{(H1)}] \textbf{Spaces and hypotheses.}
The formal ambient space is $\R^n\times\R^n\times\R,$ with positive integers $n,r$ and a nonaffine activation function $\sigma:\R\to\R$ of class $C^{r+1}.$
The target maps are smooth global diffeomorphisms, and the ContNN maps are diffeomorphisms of class $C^r.$

\item[\textbf{(H2)}] \textbf{Contact condition.}
The formal contact form is
\[
  \alpha=dz-\sum_{i=1}^n y_i\,dx_i.
\]
The formal coorientation-preserving contact condition is precisely
\[
  \phi^*\alpha=\lambda\alpha,\qquad
  \lambda>0.
\]

\item[\textbf{(H3)}] \textbf{Network architecture.}
The formal definitions of the general ContNN layers, their scalar neural networks, and their finite compositions agree with those in Section~\ref{sec:ContNN}.
The restricted formal architecture consists precisely of the two layer types in equation~(\ref{eq:layers}), each with a single hidden unit.

\item[\textbf{(H4)}] \textbf{Approximation property.}
The formal approximation property is uniform approximation of the map and all its partial derivatives through order $r$ on every bounded subset.
Equivalently, for every compact set $K\subset\R^{2n+1}$ and every $\varepsilon>0,$ there exists a ContNN $\Phi$ such that
\[
  \max_{|\beta|\leq r}\sup_{p\in K} \left|\partial^\beta(\Phi-\phi)(p)\right| <\varepsilon.
\]
Here the equivalence follows from the compactness of the closure of every bounded subset of $\R^{2n+1}.$
Both directions of the equivalence in Theorem~\ref{thm:main} are formally verified, including the restricted architecture.

\end{enumerate}

The four correspondence checks above were confirmed by an author, who also independently executed the Lean verification on a separate computer.

\subsection{The approximation condition}
\label{sec:uniform}
The type \leanid{Phase (Fin n)} is $\R^n\times\R^n\times\R$ and \leanid{MapE (Fin n)} is its space of self-maps.
For a list $a$ of $j$ coordinate directions, \leanid{orderedPartial} differentiates in those directions, allowing repetitions.
The empty list gives the value.
The two copies of \leanid{Fin n} index $x$ and $y,$ and \leanid{Unit} indexes $z.$
In \leanid{PaperLength.lean} the Euclidean length is defined by
\par
\smallskip
\begin{LeanCode}
def paperLength {n : ℕ} (p : Phase (Fin n)) : ℝ :=
  Real.sqrt ((∑ i, (p.1 i)^2) + (∑ i, (p.2.1 i)^2) + p.2.2^2)
\end{LeanCode}
\smallskip
In \leanid{Uniform}, one map $G$ and one bound $b<\varepsilon$ work simultaneously for all points of the bounded set $K$ and all orders $0\le j\le r.$
This is the uniform error of Notation~\ref{def:norms}, including on sets where the supremum need not be attained.
The auxiliary predicate \leanid{Near} uses Fr\'echet derivatives on compact sets.
The equivalence below uses \leanid{near_iff_standard_partials} to pass to bounded sets and coordinate partials.
The proved inequalities $\|v\|_\infty\le |v|_2\le (2n+1)\|v\|_\infty$ then allow the common choice $b=\varepsilon/2$ in the forward direction.
\par
\smallskip
\begin{LeanCode}
import ContNN
import PaperLength

noncomputable section
namespace ContactNN
open scoped ContDiff

def Uniform {n : ℕ} (r : ℕ) (C : MapE (Fin n) → Prop) (F : MapE (Fin n)) : Prop :=
  ∀ K : Set (Phase (Fin n)), Bornology.IsBounded K → ∀ ε : ℝ, 0 < ε →
    ∃ G, C G ∧ ∃ b : ℝ, 0 ≤ b ∧ b < ε ∧ ∀ x ∈ K, ∀ j ≤ r,
      ∀ a : Fin j → Fin n ⊕ Fin n ⊕ Unit,
        paperLength (orderedPartial (phaseBasis (Fin n)) G j a x -
          orderedPartial (phaseBasis (Fin n)) F j a x) ≤ b

theorem near_iff_uniform {n r : ℕ} {C : MapE (Fin n) → Prop} {F : MapE (Fin n)}
    (hf : ContDiff ℝ r F) (hc : ∀ G, C G → ContDiff ℝ r G) :
    Near r C F ↔ Uniform r C F := by
  rw [near_iff_standard_partials hf hc]
  constructor
  · intro h K hK ε he
    let d := 2 * (n : ℝ) + 1
    have hd : 0 < d := by unfold d; positivity
    obtain ⟨G,hG,u⟩ := h K hK (ε / 2 / d) (div_pos (half_pos he) hd)
    refine ⟨G,hG,ε/2,(half_pos he).le,half_lt_self he,fun x hx j hj a => ?_⟩
    apply (paperLength_bounds _).2.trans
    have e := u x hx j hj a
    rw [dist_eq_norm] at e
    rw [mul_comm]
    exact ((lt_div_iff₀ hd).mp e).le
  · intro h K hK ε he
    obtain ⟨G,hG,b,_,hb,u⟩ := h K hK ε he
    refine ⟨G,hG,fun x hx j hj a => ?_⟩
    rw [dist_eq_norm]
    exact lt_of_le_of_lt ((paperLength_bounds _).1.trans (u x hx j hj a)) hb
\end{LeanCode}

\subsection{The theorem and its proof}
\label{sec:leantheorem}
In the namespace \leanid{ContactNN}, \leanid{Diffeo} requires a smooth map with a smooth two-sided inverse.
\leanid{DiffeoAtOrder r} requires $C^r$ regularity of both.
The predicate \leanid{Positive F} means that $F^*\alpha=\lambda\alpha$ for some everywhere positive function $\lambda.$
The class \leanid{Net false} $\sigma$ allows both general layers of Section~\ref{sec:ContNN}.
The flag \leanid{false} leaves the conformal factor free.
The class \leanid{One} $\sigma$ uses only~\eqref{eq:layers} with $m=1$ in~\eqref{eq:scalarNN}, including the output bias.
Both classes allow arbitrary finite compositions.
Each contains the identity by setting the learned functions to zero.

The declarations in \leanid{Layers.lean} use $(q,p,z)=(x,y,z).$
There \leanid{Scalar} is~\eqref{eq:scalarNN}, \leanid{ridge} is its width-one case, and \leanid{affine} applied to $\rho,c$ is $A_{e^\rho,c}$ since $\nabla e^\rho=e^\rho\nabla\rho.$
The maps \leanid{legendre} and \leanid{unlegendre} are $L$ and $L^{-1}.$
Thus the second alternative in \leanid{Layer} is precisely $B_{e^\rho,c}.$
The definition \leanid{pull} evaluates $\alpha_{F(x)}(DF_xv)$ on each vector $v.$
\par
\smallskip
\begin{LeanCode}
theorem paperTheorem (n r : ℕ) (hn : 1 ≤ n) (hr : 1 ≤ r)
    (σ : ℝ → ℝ) (hs : ContDiff ℝ (r+1 : WithTop ℕ∞) σ) (hna : Nonaffine σ) :
    (∀ G : MapE (Fin n), Net false σ G → DiffeoAtOrder r G ∧ Positive G) ∧
    ∀ F : MapE (Fin n), Diffeo F →
      (Positive F ↔ Uniform r (Net false σ) F) ∧
      (Positive F ↔ Uniform r (One σ) F) := by
  letI : Nonempty (Fin n) := ⟨⟨0,hn⟩⟩
  refine ⟨fun _ => network_contact hr hs, fun F df => ?_⟩
  have reg (G : MapE (Fin n)) (g : Net false σ G) : ContDiff ℝ r G :=
    (network_contact hr hs g).1.1
  have full := near_iff_uniform (sm_k df.1 r) reg
  have one := near_iff_uniform (sm_k df.1 r) (C := One σ) (fun G g => reg G g.full)
  have suff (h : Positive F) : Near r (One σ) F := by
    obtain ⟨θ,p⟩ := L42 df (positive_iff.mp h)
    exact (endpoint_gamma r p).trans (fun _ w => gamma_near hr hs hna w)
  have inc (h : Near r (One σ) F) : Near r (Net false σ) F :=
    h.mono (fun _ g => g.full)
  have nec (h : Near r (Net false σ) F) : Positive F :=
    positive_iff.mpr (necessary_near hr hs df h)
  exact ⟨⟨fun h => full.mp (inc (suff h)), fun h => nec (full.mpr h)⟩,
    ⟨fun h => one.mp (suff h), fun h => nec (inc (one.mpr h))⟩⟩

end ContactNN
end

#check ContactNN.paperTheorem
#print axioms ContactNN.paperTheorem
\end{LeanCode}
\smallskip
\noindent
\textit{Reading the proof.}
The declaration \leanid{network_contact} gives the first assertion.
For sufficiency, \leanid{L42} constructs a smooth contact isotopy from the identity to $F$ on all of $\R^{2n+1}.$
It uses contact dilations and linear symplectic paths.
The declaration \leanid{endpoint_gamma} approximates its endpoint by elements of $\Gamma$ (Definition~\ref{def:gamma}), and \leanid{gamma_near} approximates each such element by a width-one network.
For necessity, \leanid{necessary_near} passes the contact condition to the limit.
The inclusion of width-one networks in the full class gives sufficiency for the full class and necessity for the width-one class.

\smallskip
\noindent
\textit{Reproducing the check.}
In the unpacked \leanid{ContNN-Paper} project, run \leanid{bash verify.sh} with Lean and Mathlib v4.24.0.
The last command in the listing reports exactly \leanid{propext}, \leanid{Classical.choice} and \leanid{Quot.sound}.
The commands in \leanid{Audit.lean} print the definitions and the axioms used by the intermediate theorems.
Those in \leanid{Inputs.lean} print the Mathlib statements used for External result~\ref{ext:stone} and for the convolution argument.

\end{document}